\documentclass[sigconf,nonacm]{acmart}

\usepackage{booktabs}
\usepackage{multirow}
\usepackage{array}
\usepackage{float}
\usepackage{makecell}
\usepackage{threeparttable}
\usepackage{subfig}
\usepackage{hyperref}
\usepackage{hyperxmp}
\usepackage{subcaption}
\usepackage{algorithm}
\usepackage{algorithmic}

\copyrightyear{2026}
\acmYear{2026}
\setcopyright{cc}
\setcctype{by}
\acmConference[ICVGIP 2026]{Indian Conference on Computer Vision, Graphics, and Image Processing}{December 21--24, 2026}{Kolkata, India}
\acmBooktitle{Indian Conference on Computer Vision, Graphics, and Image Processing (ICVGIP 2026), December 21--24, 2026, Kolkata, India}

\begin{document}
\title{Rethinking Classical Priors in Deep Microscopy Super-Resolution: A Hypothesis-Driven Analysis}

\author{Debasish Dutta}
\orcid{0000-0003-0315-3873}
\affiliation{%
  \institution{Gauhati University}
  \city{Guwahati}
  \state{Assam}
  \country{India}
}
\email{debasish@gauhati.ac.in}

\author{Deepjyoti Chetia}
\affiliation{%
  \institution{Gauhati University}
  \city{Guwahati}
  \state{Assam}
  \country{India}
}
\email{deepjyotichetia@gauhati.ac.in}

\author{Sanjib Kr. Kalita}
\affiliation{%
  \institution{Gauhati University}
  \city{Guwahati}
  \state{Assam}
  \country{India}
}
\email{sanjib959@gauhati.ac.in}

\renewcommand{\shortauthors}{Dutta, et al.}

\begin{abstract}
Microscopy image super-resolution has increasingly utilized deep learning techniques to address the limitations of diffraction-limited optics and poor signal-to-noise ratios. Recent studies have examined hybrid frameworks that integrate classical approaches, such as deconvolution and denoising algorithms, into deep learning pipelines, driven by their interpretability and grounding in imaging physics. However, the practical effectiveness of these combinations remains unclear. This study critically assesses how classical priors enhance or impede the performance of neural super-resolution models on the SRCACO-2 confocal fluorescence microscopy dataset. Additionally, the study benchmarks standard deep learning architectures (SRCNN, EDSR) in both baseline and hybrid configurations, incorporating priors such as Wiener filtering, Richardson-Lucy deconvolution, and BM3D denoising. Results indicate that while specific priors can slightly improve reconstruction quality, such as by 0.01 dB, under well-aligned degradation models, their simplistic and fixed integration introduces artifacts, suppresses learned features, or misleads the training process. These findings challenge the notion that physics-based preprocessing inherently improves learning-based restoration outcomes. This work also advocates for thoughtful and co-optimized integration strategies, such as learnable priors or plug-and-play modules, specifically designed for microscopy-related degradation and noise types. This study highlights the importance of combining expert knowledge with adaptive learning to develop robust and generalizable super-resolution pipelines for microscopy imaging.
\end{abstract}

%
%



\maketitle

\begin{center}
\small
\textit{
Accepted at the Indian Conference on Computer
Vision, Graphics and Image Processing
(ICVGIP 2026), Kolkata, India.
}
\end{center}

\section{Introduction}
Deep learning (DL) has revolutionized the field of image restoration and enhancement, offering significant performance gains across tasks such as denoising, deblurring, and super-resolution (SR).  Due to the image degradation process being fundamentally different from the natural image setting, microscopy imaging, especially in fluorescence modalities, is affected by complex degradation processes, which include diffraction blur, photon noise, and optical aberrations. Classical image restoration techniques—such as Wiener filtering, Richardson–Lucy deconvolution, and BM3D denoising—have long been used to mitigate these distortions using well-defined physical priors. \cite{dutta2024} These methods leverage the explicit domain knowledge well to recover the image, both structure and resolution, which is evident through their interpretabiity as well as effectiveness even in low signal-to-noise (SNR) ratio.
Meanwhile, DL based SR models have emerged as state-of-the-art solutions across various imaging domains, including microscopy, where high resolution reconstruction is critical for analysis and other downstream tasks. Following this, recent research has extensively explored hybrid SR frameworks where they integrate these classical priors with modern DL-based models.  Hybrid pipelines that combine classical techniques with neural networks have emerged as an appealing solution to bridge the gap between data-driven generalization and physics-based interpretability. These hybrid networks focus on utilizing the prior image data like their acquisition data or point spread function (PSF) and use them as a feature for the DL model while training it. In microscopy imaging, this approach is justified due to the prevalence of well-developed and understood degradations in fluorescence microscopy, but despite their intuitive appeal, such hybrid networks might introduce additional artifacts that can undermine the learning process.

So, despite the theoretical incitement, benefits and limitations of incorporating classical priors into deep neural architectures remain insufficiently quantified, especially for microscopy, where the fidelity of cellular and subcellular structures is paramount.

This work presents a systematic empirical study to assess the impact of classical priors on deep SR models within the domain of microscopy imaging. Using representative architectures and classical techniques, both standalone and hybrid configurations on confocal fluorescence microscopy data are evaluated.





To test this hypothesis, a comprehensive experimental framework that utilizes traditional image enhancement algorithms in conjunction with modern DL SR models, all under a unified evaluation pipeline is used.






\section{Related Work}

Deconvolution, interpolation, and denoising are classical\cite{Gonzalez_Woods_2018} low-level problems in computer vision that aim to recover and restore distorted images. Traditionally, methods like deconvolution and denoising restore blurred and noisy images by first estimating the cause of distortion and then using this information to reverse its effects. After obtaining a sharper version of the initial image, interpolation techniques such as bicubic or linear are applied, estimating the pixel intensities of neighboring pixels to extrapolate the image into higher resolution. These techniques are effective on general images due to the interpolated pixels being on the same intensity field, but they fail in images with larger gradients or complex structures. \cite{he2011}

Classical model-based restoration is a crucial part of the SR field, especially when the forward degradation physics are clearly understood.

After the evolution and rise of DL and convolutional neural networks
(CNNs), the field of image restoration and enhancement has been
increasingly dominated by DL methods. Early SISR methods
often employ a pre-upsampling paradigm: the low-resolution (LR) input is
first interpolated (typically using bicubic interpolation) to the target
dimensions, and all convolutional processing is performed in
high-resolution (HR) space. \cite{anwar2020}

A foundational approach of the SR Convolutional Neural
Network (SRCNN), pioneered by Dong et al.~\cite{dong2015}, marked the beginning
of DL in the field of super resolution.
SRCNN used a straightforward three-layer convolutional architecture that operates directly on bicubically interpolated low-resolution (LR) images,
resulting in significant performance improvements over conventional
techniques.
Following the success of SRCNN in the field of SR, several more deeper networks,
such as VDSR, DnCNN, and IRCNN, \cite{yang2019} were introduced, building on the
foundation of SRCNN and incorporating further complexities, including
deep layers and denoising layers. Sparse-coding principles were also
reintroduced within CNNs through SCN \cite{wang2015a}, demonstrating
that handcrafted model assumptions can guide network design and
accelerate training.
Pre-upsampling methods that scale the LR image
before feature learning increase computational costs as the network's
complexity grows with the input size. To combat this, post-upsampling
network architectures were introduced, which upscale the image at the
end, enabling the model to learn primarily in the LR domain, thus
improving efficiency and allowing for a deeper, more complex network.
In parallel, Lim et al. \cite{lim2017} developed the Enhanced Deep Super-Resolution Network (EDSR), which refined the design of residual blocks by eliminating batch normalization layers and optimizing residual
connections. EDSR has proven to be highly effective across various
SR benchmarks, reinforcing the strength of deep residual
structures in post-upsampling frameworks.
The evolution of such DL SR models shows a consistent trend towards deeper
architectures, better feature utilization, and adaptive learning
techniques.

Utilizing such DL architectures and model advances, enhancement and SR from natural image benchmarks into the domain of optical microscopy. Microscopic imaging, in general, shares several common inverse problems with other natural imaging, while also presenting its unique challenges. Most types of microscopy, including bright and wide-field, fluorescence, and digital microscopy, have come
to utilize these DNN models as a backbone to develop SR Microscopy
(SRM)\cite{dehaan2020}. Jin et al. \cite{jin2020} also discussed how DL
in microscopy has shown remarkable improvements, especially in the
fields of SR, content-aware restoration, denoising, and enhancing the
signal-to-noise ratio, among others. The DNNs used to increase
magnification and resolution are primarily based on state-of-the-art
(SOTA) SR methods. Works like \cite{zhang2024a} where Zhang et al.~improved
the sub-pixel accuracy in localization microscopy using a supervised SR
deconvolution network, Yu et al. \cite{yu2021} also introduced a CNN-based
feature fusion technique to solve the problem in ptychographic
microscopy. A seminal contribution in this regard is the~Content-Aware
Image Restoration (CARE)~framework, \cite{boothe2023}, which leverages a
paired training regime to predict high-signal images from low-dose
confocal inputs.

Such microscopy-centric investigations substantiate
that the algorithmic principles developed in natural-image SR residual
learning, post-upsampling, feature modulation retain their efficacy
when confronted with optically degraded biomedical data. Ongoing
challenges include curating larger, modality-agnostic benchmarks,
enforcing biophysical fidelity to avoid hallucinations, and integrating
physics-informed priors, such as measured point-spread functions, into
end-to-end differentiable networks.



\section{Hypothesis and Contributions}
\subsection{Motivation for the hypothesis}
DL models have achieved significant success in SR across various imaging fields, including natural and biomedical images. Yet, in the case of microscopy imaging, it is mostly due to its unique capturing methods and well-defined degradation processes, unlike in general imaging conditions. In fluorescence microscopy, too, degradation is not just a theoretical downsampling, but rather a complex accumulation of factors such as photon shot noise, diffraction-limited optics, and sensor readout errors, which can sometimes be described analytically through convolution with the system's point spread function (PSF) and noise \cite{zhang2019a}.

Classical techniques, such as Richardson–Lucy (RL) deconvolution \cite{lucy1974a,richardson1972} and Wiener filtering \cite{wiener}, have long been used in microscopy to restore structure and enhance the signal-to-noise ratio (SNR), especially when ground-truth data is limited or unavailable. These methods rely on strong prior knowledge about the imaging system and provide interpretable results with deterministic outputs.

Most modern SISR research seeks to build on approaches that utilize hybrid methods, combining classical image priors with deep neural networks. These methods leverage well-established priors, such as sparsity-based techniques and self-similarity, in conjunction with data-dependent learning to enhance feature reconstruction.
Venkatakrishnan et al. \cite{venkatakrishnan2013} used classical priors from images as individual preprocessing modules in a DL pipeline. Additionally, Zerva et al.\cite{zerva2024} in their work, employ the plug-and-play prior paradigm to integrate physically observed models with learned denoisers as a preliminary step in their iterative learning loop. These methods alternate between data fidelity and learned regularization through denoising. This PnP method helped surpass traditional denoisers without over-relying on explicit optical flow, highlighting the strength of the hybrid approach.
Also, Ning et al.\cite{ning2021} developed the Model-Guided Deep Unfolding Network (MoG-DUN) for SISR, where they used a well-known analytical method before unfolding its iterative solution into a multi-layered network. This network consisted of deep denoising, non-local regularization, and reconstruction modules at each stage. Their integration into a trainable module makes MoG-DUN very effective in producing fewer artifacts while being lightweight and outperforms the SOTA methods on the standard natural images dataset.

Borkar et al.\cite{borkar2019} also shows in their paper that a pre-trained CNN exposed to real-world distortions (Gaussian blur, additive sensor noise) loses up to 25\% Top-1 accuracy; performance is only recovered after the authors insert tiny, trainable residual stacks that selectively correct the most distortion-sensitive filters while leaving the rest of the network untouched. The quasi-Newton though PnP framework, developed by Tan et al.\cite{tan2024}, also argues that directly incorporating an off-the-shelf BM3D module into their ADMM produces oscillations and lower PSNR; the refined, theory-guided variant restores convergence and quality, emphasizing that prior-driven blocks must be calibrated to optimization dynamics.

The mixed results in the current literature point to an important gap. While the concept of hybrid strategies is intuitively appealing, the actual benefits of adding classical methods into deep SR pipelines, especially in microscopy settings, are not clear. Although appealing intuitively, these hybrid approaches often rely on untested assumptions when applied to modern high-dimensional microscopy datasets.

This ambiguity calls for an empirical re-evaluation of the fundamental question: \emph{Do physics-informed priors always improve performance of a neural image restoration network or do they inadvertently constrain or interfere with the learned outcomes and representations?}

This paper presents an empirical evaluation of this question. The study involves a systematic analysis of a standard microscopy dataset, comparing traditional DL (DL) models, such as SRCNN and EDSR, both with and without classical deconvolution or denoising priors. Through comprehensive experimentation, the study assesses the extent to which these classical priors lead to consistent, measurable improvements or unintentionally reduce the effectiveness of the DL models.

\subsection{Formal hypothesis}

This study investigates the hypothesis:\\
``
Incorporating physics-informed priors, such as classical deconvolution algorithms, either as preprocessing modules or as learnable layers in deep SR networks, improves structural performance (e.g., PSNR and SSIM) in fluorescence microscopy image enhancement.
''\\
The hypothesis is based on the premise that known degradation models, when applied correctly, can enhance feature recovery or reduce the training burden for deep models. We test this belief by combining traditional deconvolution and denoising methods with representative DL architectures, and measuring whether these hybrid designs consistently yield better reconstruction quality than purely learned approaches.

\subsection{Key contributions}

The hypothesis is evaluated using a modular experimentation framework designed consisting of classical, deep, and hybrid pipelines. The main contributions are:

\begin{enumerate}
    \item A comparative evaluation of SRCNN (pre-upsampling) and
    EDSR (post-upsampling) is conducted on confocal fluorescence
    microscopy images at $\times2$ and $\times4$ scales,
    which provides a baseline performance to evaluate integration of classical prior.

    For the classical priors, classical deconvolution (Wiener, Richardson–Lucy) and denoising (BM3D) algorithms are integrated as Fixed preprocessing steps before DL training and learnable layers in the network graph for the classical priors.

    \item The effects of classical priors are examined using PSNR, SSIM, and visual comparisons, identifying both improvements and degradations across restoration techniques, network architectures, and upscaling factors.

    \item The findings challenge the prevailing belief that classical priors universally enhance DL pipelines, demonstrating cases where they do not improve, or even harm, performance.

\end{enumerate}


\section{Methodology}
\subsection{Classical Enhancement Modules}\label{classical-enhancement-modules}

Microscopy image formation often involves inherent degradation due to
optical blur and sensor noise. Deconvolution and denoising algorithms
attempt to reconstruct the latent, clean image.
\(I_{\text{clean}}(x, y)\) from the degraded version
\(I_{\text{noisy}}(x, y)\), which is typically modeled as:
$$I_{noisy}(x, y) = I_{clean}(x, y) \ast h(x, y)$$ where $(\ast)$
denotes convolution, and~ \(h(x, y)\)~ represents the PSF. This
degradation, coupled with photon shot noise in fluorescence microscopy,
makes classical restoration algorithms a relevant starting point for
enhancing image quality.
While, image denoising algorithms focus on removing the noise present in the captured image while
preserving its structural and textural details, mostly by estimating the
noise or some try to mimic the original image without noise will be.
Noise in microscopy images arris from multiple sources, but mostly from photon shot noise or motion.

The algorithms selected for this study are
\textit{Wiener filtering} that provides
regularized inverse deconvolution and \textit{Richardson-ucy}
employs iterative deconvolution, while \textit{BM3D} utilizes
non-local statistical denoising.
These selection enables a controlled investigation of complementary restoration mechanisms rather than an exhaustive
evaluation of classical image priors.

\subsubsection{Wiener Deconvolution}\label{wiener-deconvolution}

The primary motive of deconvolution microscopy is to deal with blur and
thus it aims to reverse the blur effects by performing a convolution
operation on the degraded image since the image also got degraded
through convolution of the original image with a noisy objects. Once
such way is to apply a filter that helps perform the reverse
convolution. Based on such filtering method, the Wiener filter was introduced to
addresses the shortcomings of the inverse filter by incorporating prior
knowledge of the noise. It minimizes the mean square error between the
restored and true image, that assumes both the image and noise are
stochastic processes. The Wiener filter in the fourier domain is
expressed as:
\[F_{clean}(u, v) = \frac{H(u, v)}{|H(u, v)|^2 + \frac{S_n(u, v)}{S_i(u, v)}} F_{noisy}(u, v),\]
\emph{where} $H(u, v)$ is the complex conjugate of~ $H(u, v)$ ,
and~ $S_n(u, v)$ and $S_i(u, v)$ are the power spectral densities
of the noise and the image, respectively. The Wiener filter balances the
trade-off between inverse filtering and noise smoothing, making it
effective in various imaging scenarios, though its performance depends
on accurate estimation of $S_n(u, v)$ and $S_i(u, v)$.

\subsubsection{Richardson-Lucy}\label{richardson-lucy}

To increase the efficacy of filtering algorithms, iterative algorithms
were adapted where they run in successive cycles to keep on improving
the results.
The Richardson-Lucy (RL) algorithm is an iterative deconvolution method
grounded in maximum likelihood estimation under a Poisson noise
model that is common in fluorescence microscopy. Unlike Wiener filtering, RL
is spatial-domain based and works well even in low-light conditions. The
continuous formulation of the image formation process between the
observed noisy image $I_{noisy}$ and the clean image~ $I_{clean}$ is modeled
as:
\[I_{noisy}(x, y) = \int I_{clean}(x{\prime}, y{\prime}) h(x - x{\prime}, y - y{\prime}) dx{\prime} dy{\prime}.\]
The RL iterative update rule is given by:
$$I_{clean}^{(k+1)}(x, y) = I_{clean}^{(k)}(x, y) \cdot \left[ \frac{I_{noisy}(x, y)}{(I_{clean}^{(k)} \ast h)(x, y)} \ast h(-x, -y) \right],$$
where,~\(k\)~denotes the iteration step. This iterative refinement
sharpens image details progressively and is particularly well-suited for
recovering fine structures in biological images. This method is
particularly effective for microscopy images with low-light conditions,
though it may introduce artifacts after excessive iterations.

\subsubsection{Block-Matching and 3D Filtering (BM3D)}\label{block-matching-and-3d-filtering-bm3d}

BM3D \cite{dabov2007} is an advanced denoising algorithm that combines block-matching, collaborative filtering, and wavelet shrinkage in a 3D transform domain.
This algorithm uses self-similarity in images by grouping similar patches and
collaboratively filtering them. It uses the following steps:

\begin{enumerate}
\def\labelenumi{\arabic{enumi}.}
\item
  Block Matching: Identify similar patches \(P_{i}\) with high
  similarity in the image and group them into a 3D array (group).
\item
  Collaborative Filtering: Apply a 3D transform (e.g., DCT or
  wavelet) to each group, threshold the coefficients, and
  inverse-transform the result.
\item
  Aggregation: Combine the filtered patches to form the denoised image. If~ $P_i$ represent a patch centered at pixel~ \(i\) , then the algorithm minimizes the error: $\min \|P_i - \hat{P}_i\|^2 \quad$, subject to constraints on group similarity. Although it achieves high quality denoising and fine preserving, it requires fine tuning of its parameters to achieve optimal results which increases the computational load.
\end{enumerate}

Each of these classical enhancement techniques-Wiener deconvolution,
Richardson-Lucy iterative refinement, and BM3D
denoising, targets different aspects of the image degradation process. Their modular and interpretable nature makes
them attractive candidates for integration with DL pipelines.

In this study, both fixed (preprocessing) and learnable versions of these modules are explored to assess whether such hybrid integration truly enhances downstream SR performance in microscopy imaging.

\subsection{Deep Learning Super-Resolution Models}\label{deep-learning-super-resolution-models}

Classical techniques while offering mathematically definite and
interpretable solutions, modern DL models have shown
unrivaled success in recovering high-frequency textures and improving
image features and resolutions. These models works by learning a mapping
function \(\mathcal{F}\theta: I{\text{LR}} \rightarrow I_{\text{SR}}\),
parameterized by weights \(\theta\), to reconstruct a high-resolution
(HR) image from a low-resolution (LR) input. Microscopy images often
contain high noise and low contrast, making them ideal to evaluate the
robustness and generalization of deep SR models. In this
study, two representative model families based on their architectural
design and upsampling strategies are taken to test the effectiveness of
deep SR models when combined with classical algorithms in fluorescence
microscopy images\cite{wang2021}.

\subsubsection{Pre-upsampling super-resolution}\label{pre-upsampling-super-resolution}

Due to the lack of model complexities in the initial times of
deep-learning, the LR image is first expanded by a fixed kernel using
standard classical algorithm and then was passed onto a CNN which then
refines the blurry high-resolution draft into a proper super-resolved
image. This process is termed as a \emph{pre-upsampling} method. SRCNN
\cite{dong2016d} was one of the initial works done in the field of SISR. SRCNN
used a bicubic interpolation is used to upscale the image beforehand
passing onto the CNN module. This CNN is trained on the same size input
and output images, to get the output SR image as close to the HR image
as possible. In these methods, the CNN works on refining the upscaled
image, and this upscaled image is due to the results of pre-difined
interpolation methods. So, this study target this upscaling method to
check on whether knowing about image priors and then upscaling has any
effect on the final result or not. Apart from SRCNN, there are also
different models which uses a differ from it through the usage of a
different loss function, or a deeper CNN block, but essentially down the
hood all these follow the same principle of upsampling and the refining
the image. But these types of networks has a relatively higher
computational load due to them working on the higher resolution images
all the way.

Formally, the image is first interpolated to the desired resolution as:
$$\mathbf y\in\mathbb R^{c\times H\times W},$$

where $\uparrow_s(\cdot)$ is the bicubic upsampler of scale $s$, and $c$ is the number of channels (e.g., 1 for grayscale, 3 for RGB) and $H$ and $W$ are the height and width of the image.

Then, this upsampled image is feed to the network as
\[\mathbf x_0 = \uparrow_s(\mathbf y).\] The objective is to learn a
mapping where \(\mathcal R_{\theta}\) estimates the residual
high-frequency content \(\mathcal F_{\theta}\)

\[\mathcal F_{\theta} : \mathbf x_0 \longrightarrow \hat{\mathbf x} = \mathbf x_0 + \mathcal R_{\theta}(\mathbf x_0).\]

This family is attractive for microscopes because \emph{all operations
run in HR space}---ideal when the target resolution (×2, x4) still fits
VRAM but the physics‐based interpolation kernel removes additional
artifacts before learning and refining for a higher resolution. SRCNN
serves as the lightweight baseline, has three convolutional layers with
kernel size of (9x9), (5x5) and (5x5) with 128, 64 and 1 features
respectively. The forwards propagation is given as:

\[\mathbf z_1 = \sigma(\mathbf W_1 * \mathbf x_0),\; \mathbf z_2 = \sigma(\mathbf W_2 * \mathbf z_1),\; \hat{\mathbf x}= \mathbf W_3 * \mathbf z_2 .\]

\subsubsection{Post-upsampling super resolution}\label{post-upsampling-super-resolution}

On the other side, in these types of SR methods, the feature learning
and pixels refinement takes place in the original LR image space and
then it goes through the upsampling layers at the end, via sub-pixel
convolutions or transposed filters to get the resultant super-resolved
image. The primary aim was for these types of models was to reduce the
computational costs which would have enable to go for a deeper model as
a result. Also, it helps the model learn the intricacies from the
original image as much as possible. In the recent times, these types is
mostly being used.

Given LR input \(\mathbf y\) the model performs $\mathbf f = \Phi_\theta(\mathbf y) \in \mathbb R^{c\cdot s^{2}\times H\times W},\quad \hat{\mathbf x} = \text{PixelShuffle}(\mathbf f,s).$

Different models like the EDSR, VDSR, RCAN, RDN, CARN \cite{moser2023} utilize this type
of overall architecture so that they can employ advanced layers and
kernels like residual or attention layers onto the CNN part for it to
learn and map the more complex features.

\begin{figure}[ht]
    \centering
    \subfloat[]{\includegraphics[width=3.2in]{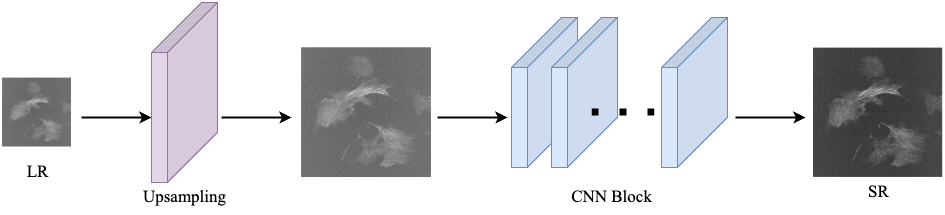}%
    \label{fig_pre_sr_arch}}
    \hfil
    \subfloat[]{\includegraphics[width=3.2in]{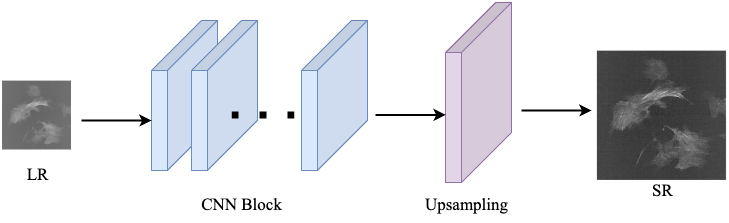}%
    \label{fig_post_sr_arch}}
    \caption{(a) Pre Upsampling SR. (b) Post Upsampling SR.}
    \label{fig_sr_arch}
\end{figure}

One from each type is chosen in this study to work as the baseline model
to test out the efficiacy of the classical techniques.
Their different feature extraction and reconstruction strategies
enable a controlled investigation of prior
integration across representative neural
architectures, rather than exhaustive benchmarking
of contemporary SR models.

\subsubsection*{SRCNN}\label{srcnn}

In this deep learning model\cite{dong2016d} , as one of the pioners in SR modelling it
uses a CNN from end-to-end. First it upscales the LR image using bicubic
interpolation \(Y\) and then the model targets the resultant image
\(F(Y)\) to be as close as the ground truth HR iimage \(X\).
In \textbf{SRCNN}, after the patch extraction and feature representation, non-linear mapping layer is used to learn the intricate details and features of the images and these feature maps are mapped onto a \(n_2\) dimensional feature
map. This means it extracts not a direct patch of the image but a important feature extraction from the extracted patch of the interpolated image. And finally a third layer is used to reconstruct the super-resolved image.

\subsubsection*{EDSR}\label{edsr}

EDSR\cite{lim2017c} model uses the existing residual network architecture and develops
a simpler version to learn the intricate details and artifacts from the
LR image. It consists of four major block where the first three
constitutes towards learning the details and the final layer is the
upsampling block, which upsamples the images to the desired resolution.
After the Initial Feature Extraction blocks, it uses stacks of Deep Residual Blocks along with Global Residual Connection to further stabilizes the training and
allows for a deeper network. This residual connection also bypasses all the residual blocks, thus also helps maintain a smooth gradient flow from output to input. And finally, an upsampling layer is used to generate the final high-resolution image.

All the models are trained using the L1 pixel loss given in \ref{eq:l1}.

\begin{equation}
\mathcal{L}(\theta) = \frac{1}{N} \sum_{j=1}^{N} \| I_{SR}^{(j)} - I_{HR}^{(j)} \|_1
\label{eq:l1}
\end{equation}

\subsection{Integration Strategies}\label{integration-strategies}

Hybridization is implemented at two points in the pipeline
(Fig.~\ref{fig_pipeline_arch}) the network as a \emph{frozen}
operator, and \textbf{inside} the network as a \emph{trainable} physics
layer.~ Both variants are tested on the SRCNN (pre-upsampling) and EDSR
(post-upsampling) back-bones

\subsubsection{Classical Preprocessing Pipelines}\label{classical-preprocessing-pipelines}

In this integration strategy, classical enhancement methods (Wiener and Richardson-Lucy deconvolution, and BM3D denoising) operate independently before feeding the images to the DL model.
The goal is to reduce image degradation to simplify the subsequent SR task.

This process is modeled in Eqn~\ref{eq:classical_pre} and \ref{eq:classic_sr} where, $(\mathcal P{(\psi)})$ the classical operator with parameters $(\psi)$
that contains hand-tuned parameters (PSF size, noise power, iteration count) and $(\mathcal{F}{\theta})$ is the deep SR model parameterized by weights $(\theta)$.

\begin{gather}
    \boxed{\; \tilde{\mathbf y}= \underbrace{\mathcal P(\mathbf y;\,\psi)}{\text{Wiener / RL / BM3D}};} \label{eq:classical_pre}\\
    \tilde{\mathbf y} \quad\Longrightarrow\quad \hat{\mathbf x}= \mathcal F\{\theta\}(\tilde{\mathbf y}) \label{eq:classic_sr}
\end{gather}

\subsubsection{Learnable Classical}\label{learnable-classical}

After testing the effectiveness as a preprocessing transform on the
images, next these classical priors are added onto the enhancement
networks as a differentiable learnable layers within the neural network.
This procedure should allow the network to learn about the images
through conventional image prior data alongside the deep-feature
extraction by the SR model. This will enable the addition of data-driven
characteristics along with the classical priors to reduce the limitation
faced by the fixed hyper-parameter tuning.

The two learnable classical prior configurations explored are:
\begin{enumerate}
    \item {Learnable Wiener Layer}

    The Wiener filter is implemented as a differentiable frequency-domain
    layer within the network: \[
        \hat{\mathbf{I}}{\text{inter}} = \mathcal{F}^{-1}\left[ \frac{H{\phi}^{*}(u,v)}{|H_{\phi}(u,v)|^2 + \beta_{\phi}} \mathcal{F}(\mathbf{I}_{\text{LR}}) \right]\]

        where $(H_{\phi})$ is the Fourier transform of the learnable PSF
        (parameterized by $(\phi))$, and $\beta{\phi}$ is the learnable
        Tikhonov regularization term. Both $(\phi)$ parameters are optimized
        jointly with the network weights.

        \item Unrolled Richardson-Lucy Layer

        The Richardson-Lucy deconvolution method is integrated as an unrolled
        iterative block, with each iteration defined as:
        \[\mathbf{x}^{(k+1)} = \mathbf{x}^{(k)}\left[ \frac{\mathbf{y}}{\mathbf{x}^{(k)} \ast h_{\phi} + \epsilon} \ast h_{\phi}^{R} \right]\]

        Here, \(h_{\phi}\) is a learnable PSF kernel parameterized by \(\phi\),
        and K is the number of iterations. Parameters \(\phi\) and iteration
        count \(K\) are optimized end-to-end with the SR model. Gradients flow
        seamlessly through all iterations, allowing for joint optimization of
        classical priors with neural network parameters.

\end{enumerate}

Different approaches are used to embed these layers within the SR model.
In particularly,

\begin{enumerate}
\item
  For \textbf{SRCNN (pre-upsampling)}, the differentiable classical
  layer precedes the first convolution:
  \[\mathbf{I}{\text{LR}} \rightarrow \mathcal{D}{\phi}(\cdot) \rightarrow \text{Conv Layers} \rightarrow \mathbf{I}_{\text{SR}}\]
\item
  For \textbf{EDSR (post-upsampling)}, the classical layer sits between
  the residual blocks and the upsampling module:
  \[\mathbf{I}{\text{LR}} \rightarrow \text{Residual Blocks} \rightarrow \mathcal{D}{\phi}(\cdot) \rightarrow \text{Upsampling} \rightarrow \mathbf{I}_{\text{SR}}\]

\end{enumerate}

Joint optimization of neural network parameters (\(\theta\)) and
classical priors (\(\phi\)) is achieved via a hybrid loss function:

$$\mathcal{L}(\theta,\phi) = \lambda_1 \|\hat{\mathbf{I}}{\text{SR}} - \mathbf{I}{\text{HR}}\|1 + \lambda_2 [1 - \text{SSIM}(\hat{\mathbf{I}}{\text{SR}}, \mathbf{I}_{\text{HR}})] + \lambda_3 \|\phi\|_2^2$$
The Adam optimizer \cite{adam} is used separately for network parameters and
classical prior parameters, with smaller step sizes for \(\phi\),
preventing instability due to aggressive updates. Gradient clipping
ensures numerical stability.

The final Algorithm with Training as a learnable layer is as given in the algorithm \ref{alg:hybrid}.

\begin{algorithm}[!htbp]
    \caption{Hybrid Training Algorithm with Learnable Deconvolution Layer}
    \label{alg:hybrid}
    \begin{algorithmic}[1]
    \REQUIRE Dataset $\{(y, x^\star)\}$, Super-resolution backbone $F_{\theta}$, Deconvolution module $D_{\phi}$, Learning rates $\alpha_{\theta}, \alpha_{\phi}$, scaling factor $\eta_{\phi}$, total epochs $N$
    \STATE Initialize parameters $\theta, \phi$
    \FOR{epoch $= 1, \dots, N$}
        \FOR{each minibatch $(y, x^\star)$}
            \STATE $\tilde{x} \gets D_{\phi}(y)$ \COMMENT{Deconvolution forward pass}
            \STATE $\hat{y} \gets F_{\theta}(\tilde{x})$ \COMMENT{Super-resolution backbone forward pass}
            \STATE $L \gets \text{Loss}(\hat{y}, x^\star)$ \COMMENT{Compute hybrid loss}
            \STATE $g_{\theta}, g_{\phi} \gets \nabla_{\theta,\phi}L$ \COMMENT{Compute gradients via backpropagation}
            \STATE $\theta \gets \text{Adam}(\theta, g_{\theta}, \alpha_{\theta})$ \COMMENT{Update SR backbone parameters}
            \STATE $\phi \gets \text{Adam}(\phi, \eta_{\phi} \cdot g_{\phi}, \alpha_{\phi})$ \COMMENT{Update deconv parameters (smaller step size)}
        \ENDFOR
    \ENDFOR
    \RETURN Learned parameters $\theta, \phi$
    \end{algorithmic}
    \end{algorithm}


\section{Experimental Framework and Evaluation Design}
\subsection{Pipeline Architecture}\label{pipeline-architecture}

This study investigates the effect of classical techniques using two
primary SR backbones: \textbf{SRCNN} (pre-upsampling) and
\textbf{EDSR} (post-upsampling). To test the hypothesis, multiple
pipeline variations are used.

\begin{figure*}[!ht]
    \centering
    \includegraphics[width=0.6\textwidth]{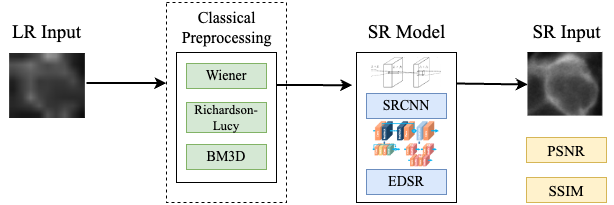}
    \caption{A visual depiction of the end-to-end experimentation pipeline.}
    \label{fig_pipeline_arch}
    \end{figure*}

Both models are tested under three configurations:

\begin{enumerate}
\def\labelenumi{\arabic{enumi}.}
\item
  \textbf{Baseline}: DL model alone (SRCNN/EDSR) without any classical
  enhancement, trained on LR-HR microscopy pairs.
\item
  \textbf{Preprocessed Hybrid}: Classical deconvolution or denoising
  algorithms (Wiener, RL, and BM3D) applied to LR images before feeding
  to the SR network.
\item
  \textbf{Embedded Hybrid}: Classical priors embedded as differentiable,
  trainable modules within the deep network.
\end{enumerate}

The classical preprocessing blocks include:

\begin{itemize}
    \item \textbf{Wiener Filter}: As a fixed preprocessing module using a synthetic Gaussian PSF.
\item
  \textbf{Richardson-Lucy (RL)}: As both a preprocessing step and a
  differentiable unrolled module (tested from 10-50 iterations)
\item
  \textbf{BM3D}: For denoising LR images before SR, with noise prior
  (\(\sigma = 0.05\))
\end{itemize}

A visual depiction of the end-to-end architecture is shown in Figure~\ref{fig_pipeline_arch}.


\subsection{Datasets and Preprocessing}
\begin{enumerate}
    \item
      \textbf{Caco-2 Dataset}: The dataset \cite{belharbi2024} provides paired low-resolution (LR) and high-resolution (HR) images for training and testing. Low-resolution images are directly taken from the dataset at scale factors of \(\times2\) and \(\times4\) for comparative evaluation.

    The Classical preprocessing is applied as follows:

    \item
      \textbf{Deconvolution}: Wiener or RL with Gaussian PSF
      (\(\sigma=0.69\), size=\(7\times7\))
    \item
      \textbf{Denoising}: BM3D with \(\sigma=0.05\)
      \item Data is patch-extracted $(64\times64)$ and normalized in $[0, 1]$ range.
    \end{enumerate}

Each experiment evaluates the performance using both \textbf{quantitative} \cite{chauhan2023}
and \textbf{qualitative} evaluation protocols. The Quantitative Metrics comprises of \textbf{PSNR (Peak Signal-to-Noise Ratio)} (Eqn \ref{eq:psnr}) and \textbf{SSIM (Structural Similarity Index Measure)} (Eqn \ref{eq:ssim}). For the \textbf{Qualitative Comparison}, visual inspection of super-resolved images to assess structural fidelity, edge sharpness, and suppression of artifacts.

\begin{equation}
    \text{PSNR} = 10 \log_{10} \left( \frac{\max(I)^2}{\text{MSE}(I_{SR}, I_{GT})} \right)
    \label{eq:psnr}
\end{equation}

\begin{equation}
SSIM=\frac{\left(2\,\mu_{I_{\mathrm{HR}}}\,\mu_{I_{\mathrm{SR}}}+C_{1}\right)
      \left(2\,\zeta_{I_{\mathrm{HR}}I_{\mathrm{SR}}}+C_{2}\right)}{\left(\mu_{I_{\mathrm{HR}}}^{2}+\mu_{I_{\mathrm{SR}}}^{2}+C_{1}\right)
      \left(\sigma_{I_{\mathrm{HR}}}^{2}+\sigma_{I_{\mathrm{SR}}}^{2}+C_{2}\right)}
\label{eq:ssim}
\end{equation}






\section{Results and Analysis}

\subsection{Baseline Results} \label{baseline-results}

First, the evaluation of the baseline performance of standard deep
learning-based super-resolution models \textbf{SRCNN} (pre-upsampling)
and \textbf{EDSR} (post-upsampling)---is conducted on the fluorescence
microscopy dataset without any classical preprocessing. The results,
presented in Table \ref{tab:baseline_scores}, report the average PSNR and SSIM scores at ×2 and
×4 upscaling factors.

\begin{table}[h]
    \caption{Baseline PSNR and SSIM scores without Classical Preprocessing}
    \begin{center}
    \begin{tabular}{|l|cc|cc|}
    \hline
    \textbf{Model} & \textbf{PSNR $\times$2} & \textbf{SSIM $\times$2} & \textbf{PSNR $\times$4} & \textbf{SSIM $\times$4} \\
    \hline
    SRCNN & 32.2483 & 0.8851 & 32.5729 & 0.8862 \\
    EDSR  & 32.2636 & 0.8847 & 32.1330 & 0.8647 \\
    \hline
    \end{tabular}
    \end{center}
    \label{tab:baseline_scores}
    \end{table}


\subsection{Classical Preprocessing to DL
models}\label{classical-preprocessing-to-dl-models}

Next, to assess the impact of classical image enhancement
techniques---\textbf{Wiener Deconvolution}, \textbf{Richardson-Lucy (RL)
Deconvolution}, and \textbf{BM3D Denoising}---as preprocessing steps
prior are used to training the DL models. Table \ref{tab:classical_preproc} presents the relative
performance gains in PSNR and SSIM over the baseline.

\begin{table}[htbp]
    \caption{PSNR/SSIM Gain with Classical Preprocessing Before DL}
    \centering
    \begin{tabular}{|l|c|c|c|}
    \hline
    \textbf{Model} & \textbf{Technique} & \textbf{$\times$2}  & \textbf{$\times$4}  \\
    \hline
    & Wiener & 0.1968 / -0.0022 & 0.0366 / 0.0000 \\
    SRCNN & RL     & 0.2725 / 0.0013  & 0.0713 / -0.0013 \\
    & BM3D   & 0.2599 / 0.0026  & -0.4807 / -0.0086 \\
    \hline
    & Wiener & 0.0608 / 0.0043  & 0.1420 / 0.0117 \\
    EDSR & RL     & 0.0161 / 0.0132  & 0.0075 / 0.0103 \\
    & BM3D   & -0.1128 / 0.0002 & -0.1607 / 0.0116 \\
    \hline
    \end{tabular}
    \label{tab:classical_preproc}
    \end{table}

These results suggest that while certain classical preprocessing methods
can slightly improve the performance of DL models (e.g., RL with SRCNN),
others like BM3D may degrade the performance at higher scales, possibly
due to over-smoothing.

\subsection{Classical Priors as Learnable Blocks}\label{classical-priors-as-learnable-blocks}

Finally, the performance gain is evaluated again when the classical
priors are incorporated directly into the DL architecture as
differentiable, learnable blocks. The results in Table \ref{tab:learnable_priors} compare these
hybrid models with their standard counterparts.

\begin{table}[htbp]
    \caption{PSNR/SSIM Gain using Classical Priors as Learnable Modules}
    \centering
    \begin{tabular}{|l|c|c|c|}
    \hline
    \textbf{Model} & \textbf{Technique} & \textbf{ $\times$2}  & \textbf{$\times$4} \\
    \hline
    SRCNN & Wiener & 0.2557 / 0.0017 & 0.0974 / -0.0032 \\
     & RL     & 0.2425 / 0.0005 & -0.4331 / -0.0101 \\
    \hline
     EDSR  & Wiener & 0.1610 / 0.0132 & 0.2347 / 0.0200 \\
      & RL     & 0.0608 / 0.0043 & 0.2468 / 0.0228 \\
    \hline
    \end{tabular}
    \label{tab:learnable_priors}
    \end{table}

From the above results, it is clear that the learnable integration of
priors, particularly deconvolution techniques, can improve reconstruction quality over static preprocessing. Notably, \textbf{EDSR + RL} and
\textbf{EDSR + Wiener} show significant performance gains,  while degrading SRCNN performance under the same scale.
This suggests that the effectiveness of learnable priors also depends on their
compatibility with the underlying SR architecture.





\subsection{Visual Comparisons}\label{visual-comparisons}

\begin{figure}[htbp]
\centering


\begin{minipage}[b]{0.10\textwidth}
    \centering
    \includegraphics[width=\linewidth]
    {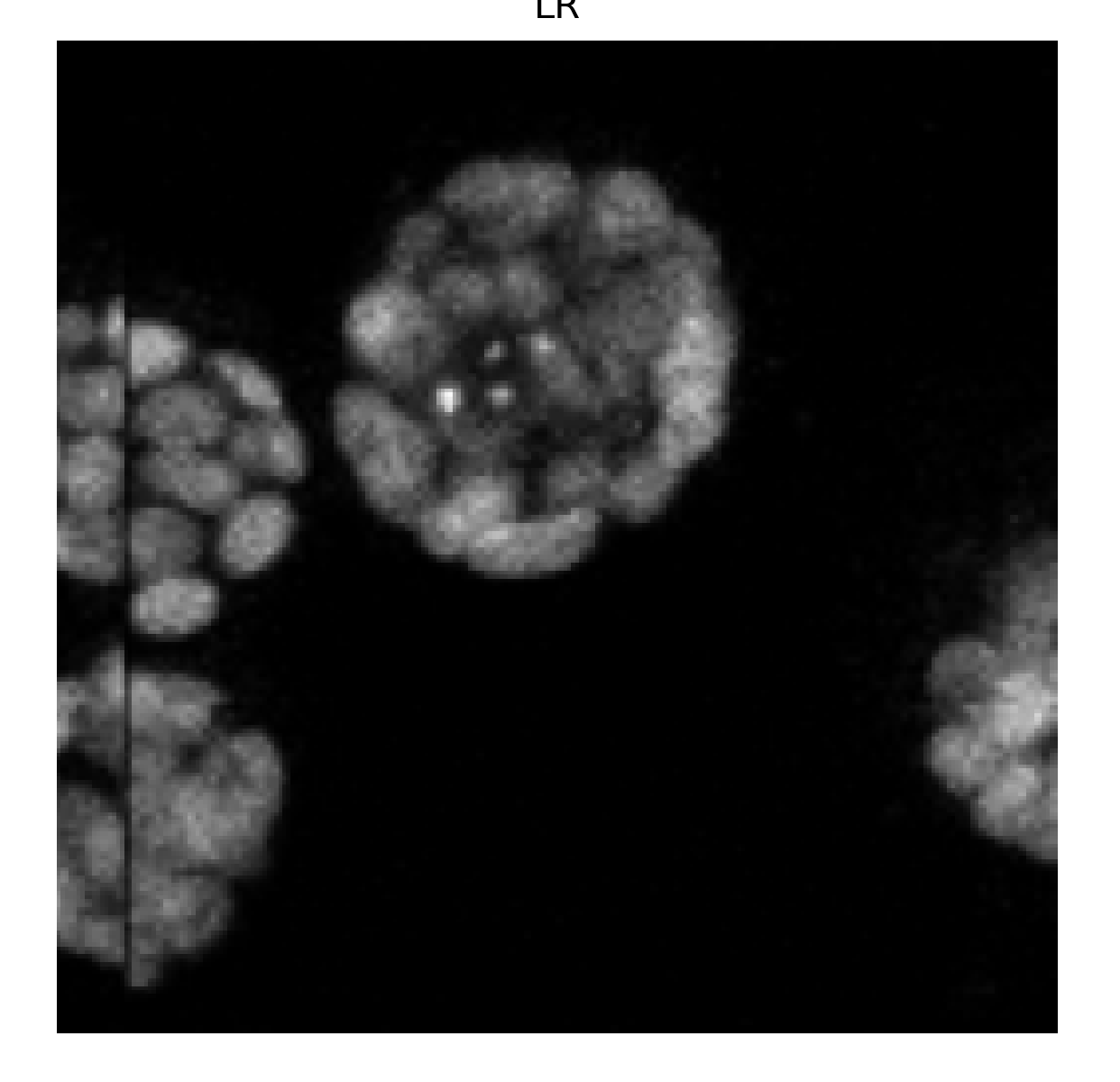}\\[-1mm]
    {\small (a)}
\end{minipage}
\begin{minipage}[b]{0.10\textwidth}
    \centering
    \includegraphics[width=\linewidth]
    {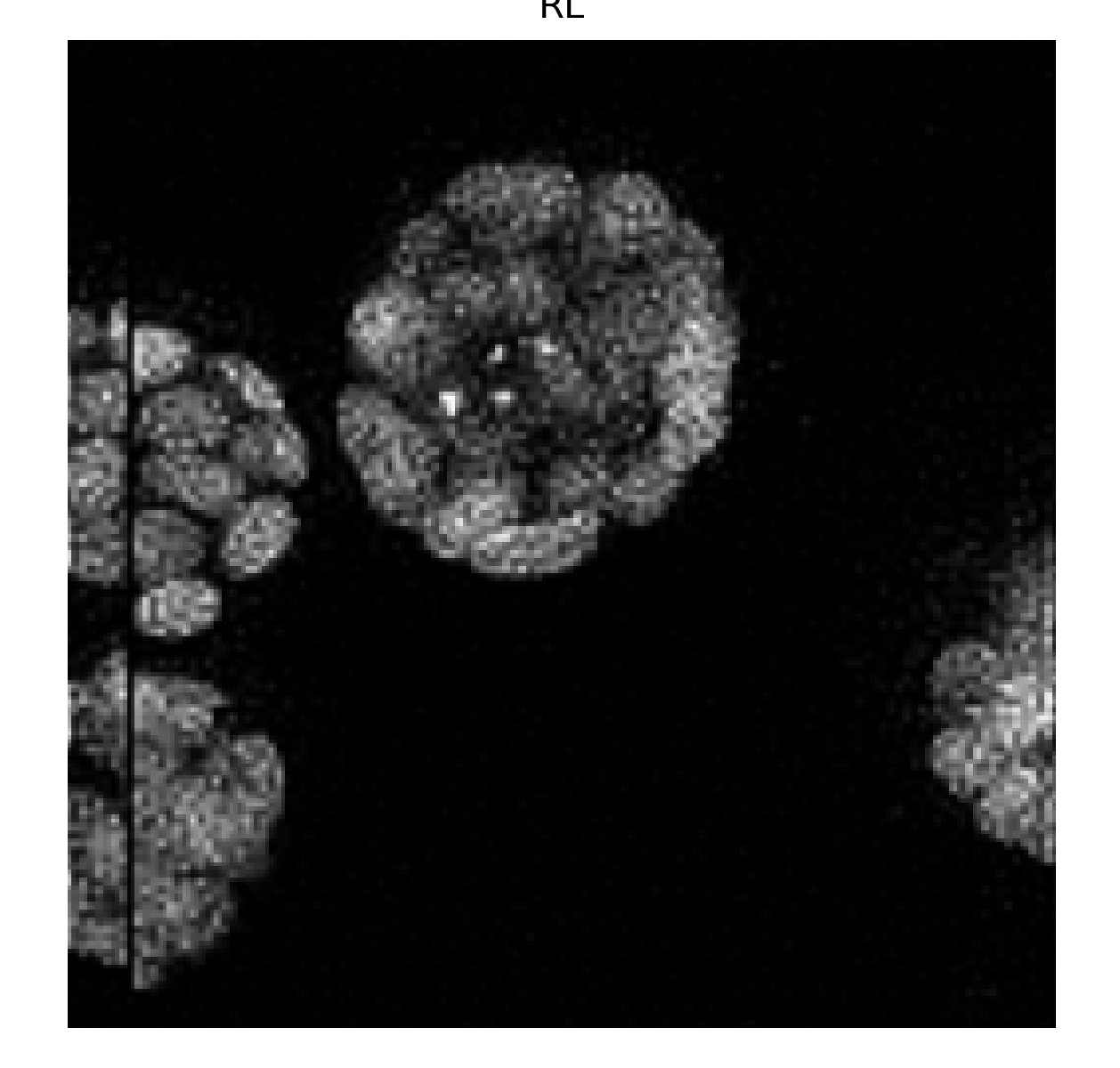}\\[-1mm]
    {\small (b)}
\end{minipage}
\begin{minipage}[b]{0.09\textwidth}
    \centering
    \includegraphics[width=\linewidth]
    {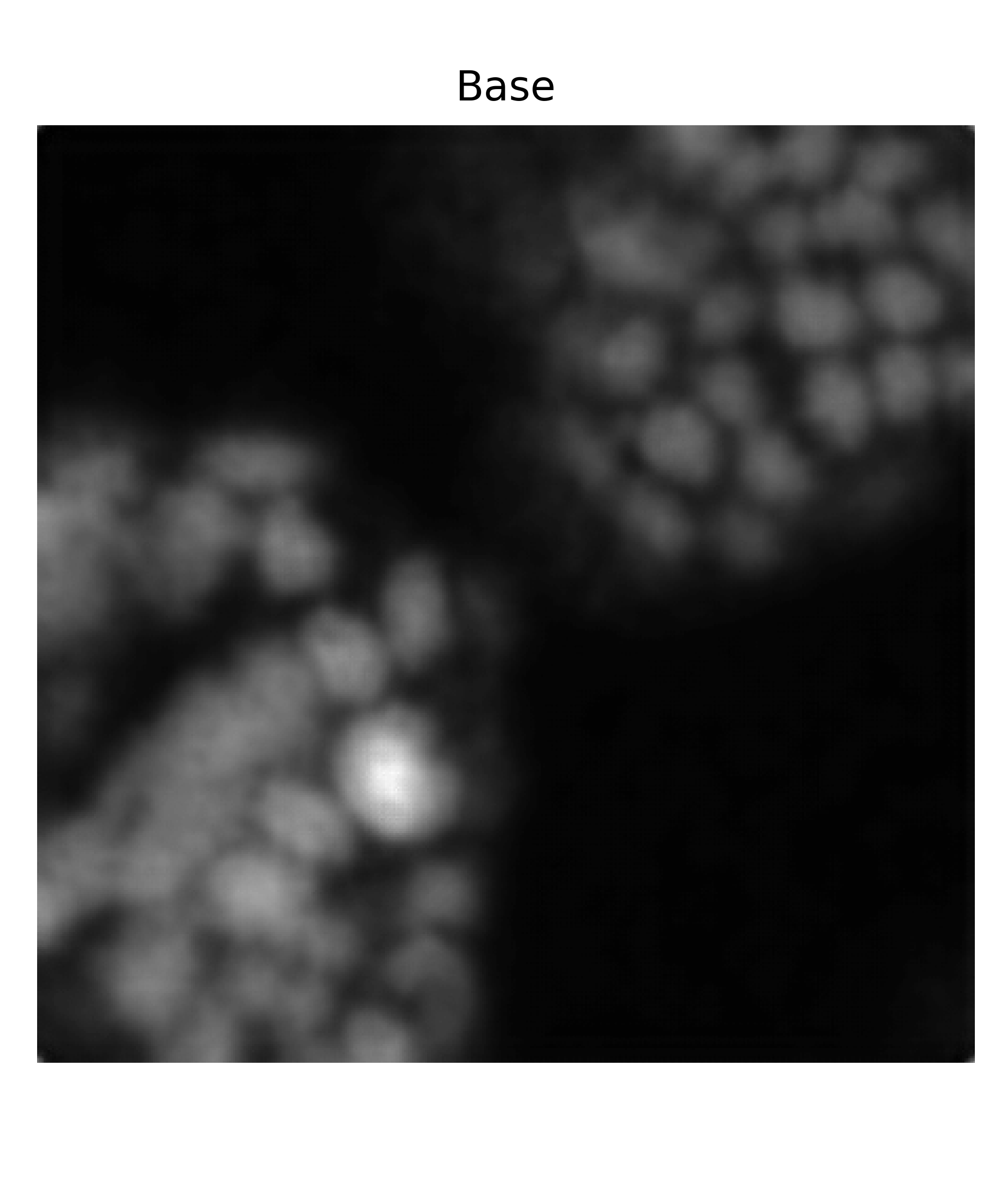}\\[-1mm]
    {\small (c)}
\end{minipage}
\begin{minipage}[b]{0.09\textwidth}
    \centering
    \includegraphics[width=\linewidth]
    {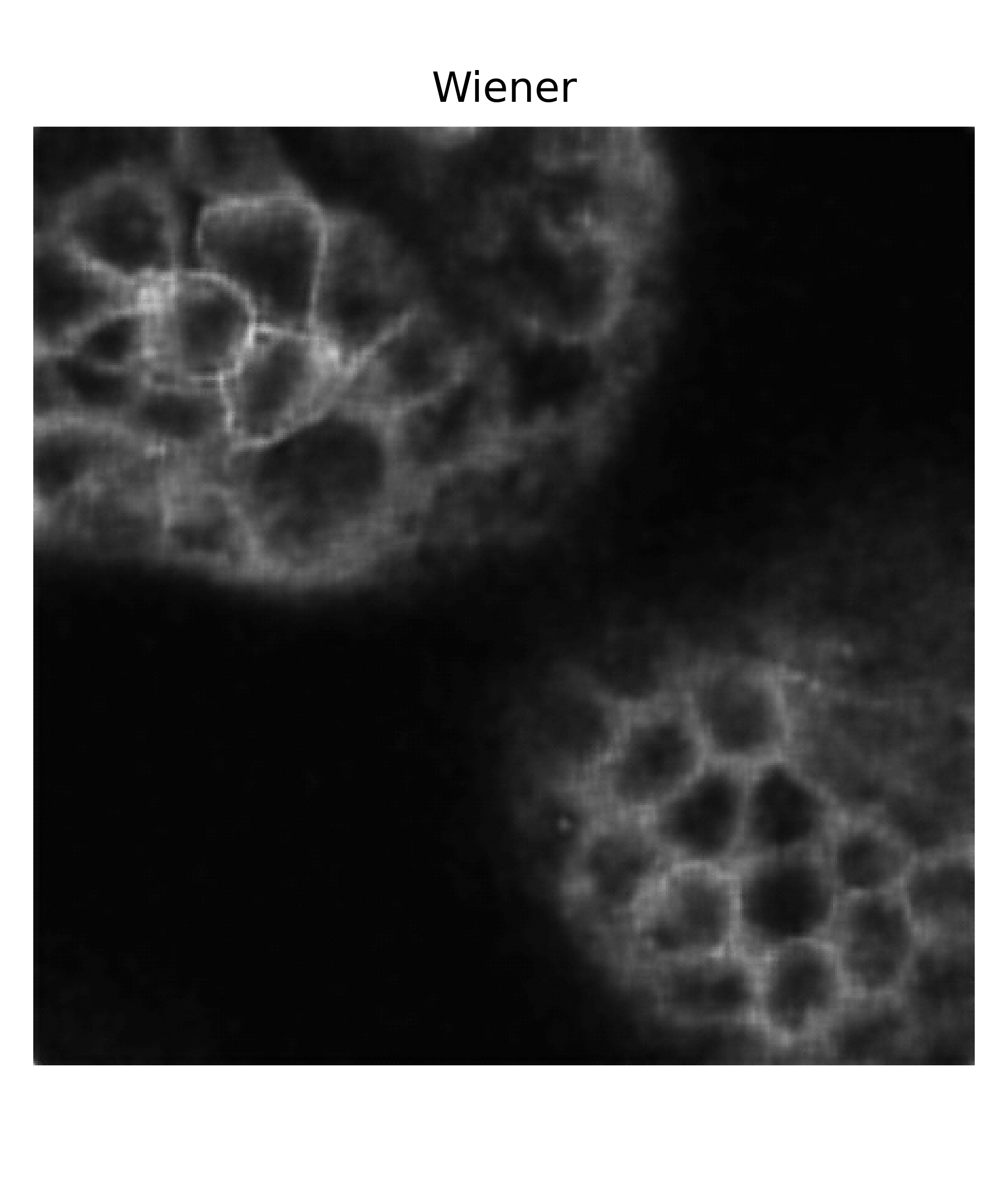}\\[-1mm]
    {\small (d)}
\end{minipage}

\vspace{0.15cm}


\begin{minipage}[b]{0.10\textwidth}
    \centering
    \includegraphics[width=\linewidth]
    {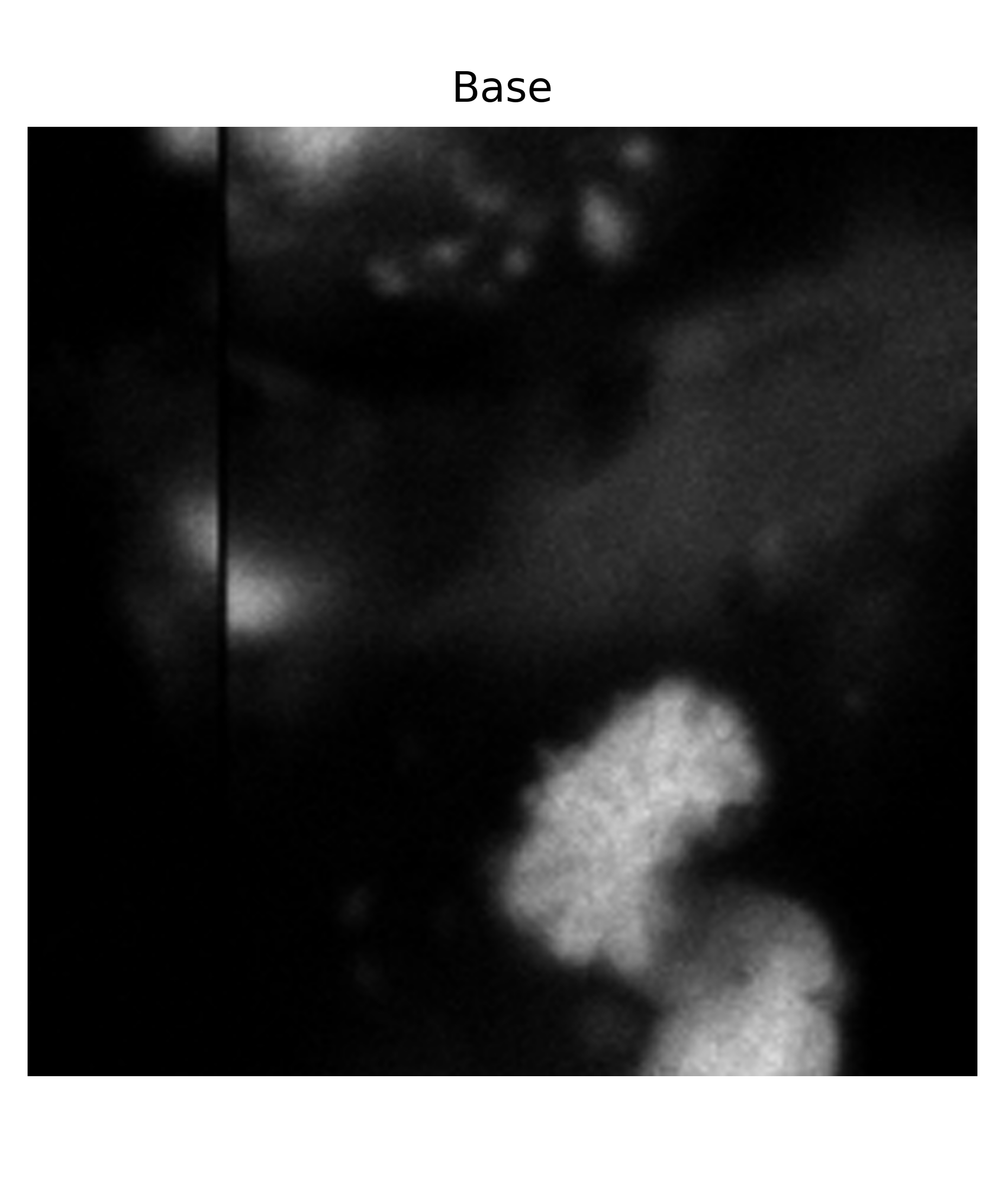}\\[-1mm]
    {\small (e)}
\end{minipage}
\begin{minipage}[b]{0.10\textwidth}
    \centering
    \includegraphics[width=\linewidth]
    {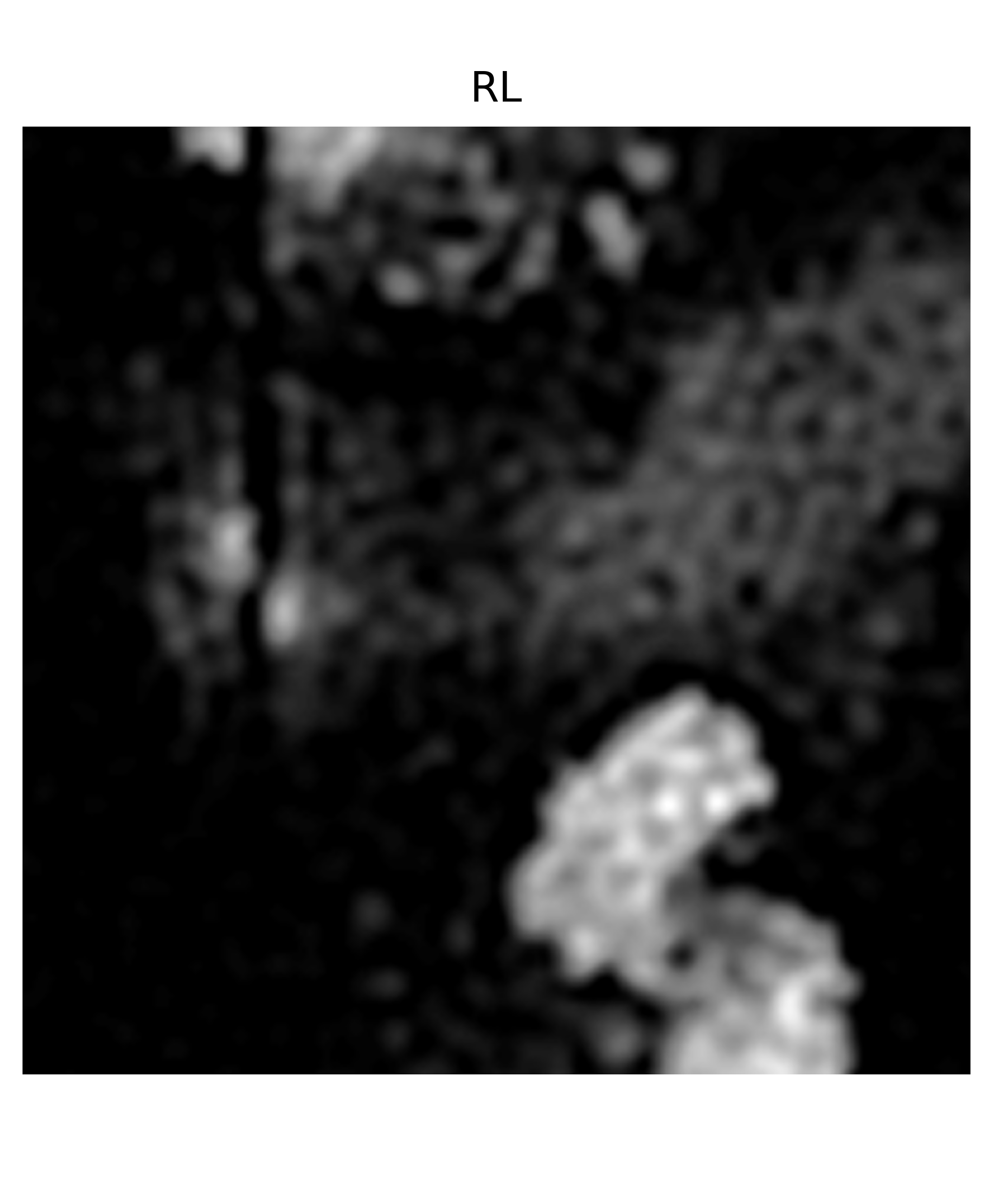}\\[-1mm]
    {\small (f)}
\end{minipage}
\begin{minipage}[b]{0.10\textwidth}
    \centering
    \includegraphics[width=\linewidth]
    {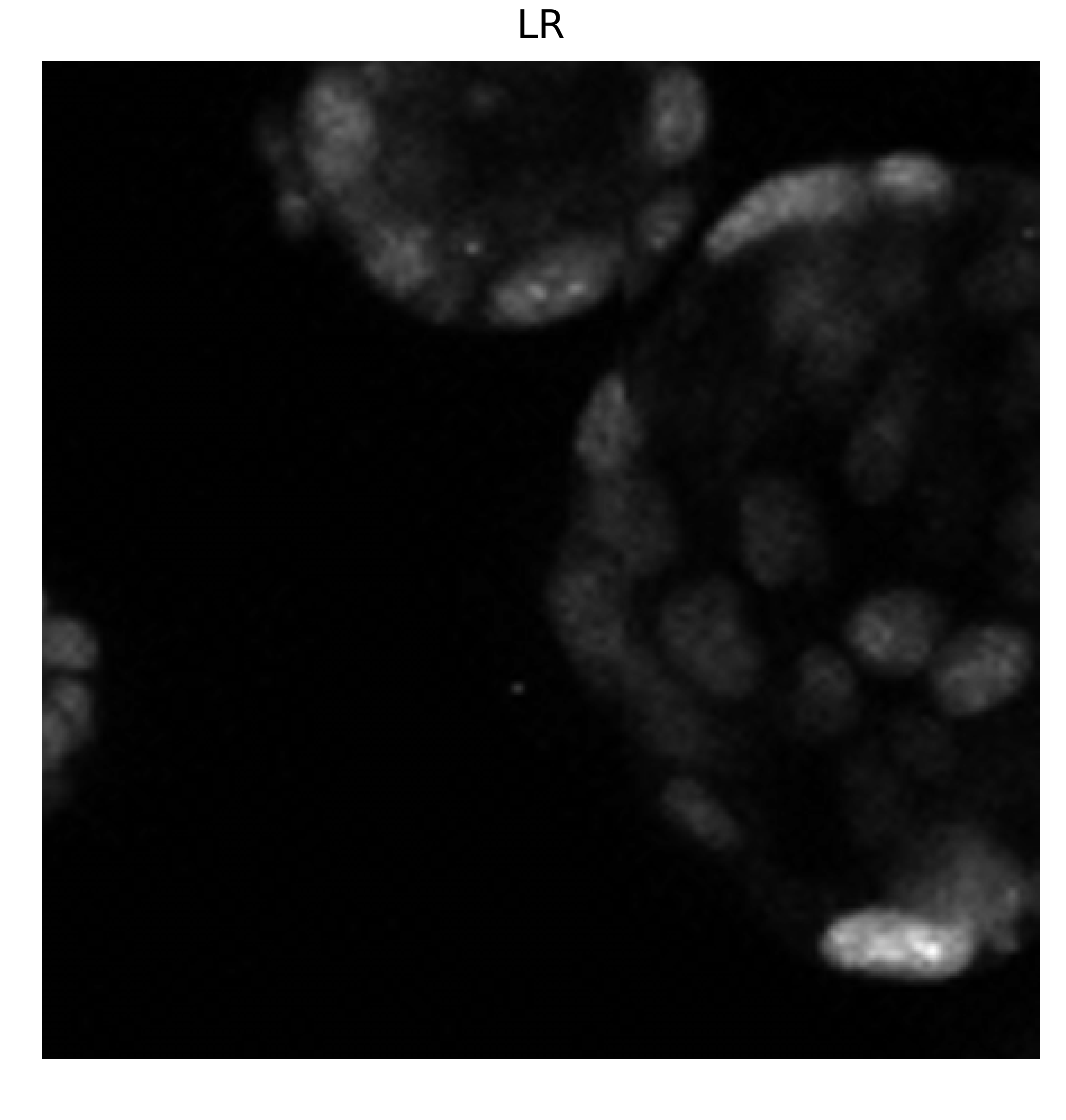}\\[-1mm]
    {\small (g)}
\end{minipage}
\begin{minipage}[b]{0.10\textwidth}
    \centering
    \includegraphics[width=\linewidth]
    {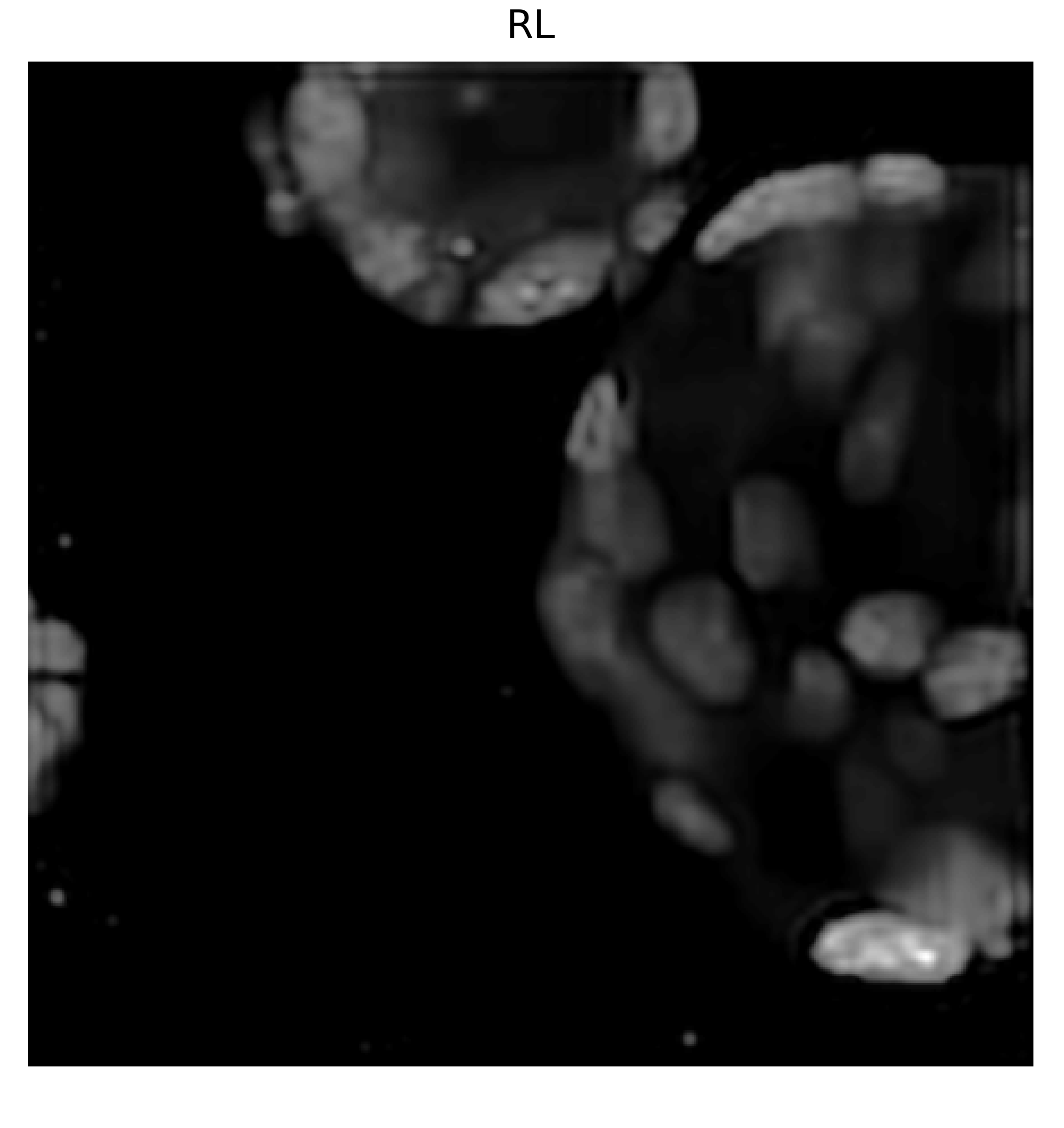}\\[-1mm]
    {\small (h)}
\end{minipage}

\caption{Comparison of preprocessing and DL-based image
enhancement methods: (a)--(b) using RL as prior to training;
(c)--(d) using wiener as preprocessing step;
(e)--(f) using RL as preprocessing with SRCNN; and
(g)--(h) using RL as hybrid learnable on EDSR.}

\label{fig:comparison}
\end{figure}

Figures~\ref{fig:comparison} show results for classical preprocessing, fixed-prior DL integration, and learnable hybrid-prior models. Fixed priors provide limited improvements but may introduce artefacts or over-smoothing, whereas learnable priors better preserve edges and structural details, especially for challenging $\times4$ super-resolution. (Only some important results are given, with the full results in the Suppl. materials.)

\section{Discussions}

\subsection{Limitations of Classical Priors in Deep Super-Resolution Models}\label{when-do-classical-priors-hurt-1}

The findings indicate that classical priors, when integrated into
DL-based SR pipelines, do not always lead to performance
improvements and can, in some cases, degrade reconstruction quality. As observed from the experiments (Tables \ref{tab:classical_preproc} and \ref{tab:learnable_priors}), techniques such as
BM3D denoising, when applied as a preprocessing step, resulted in
notable performance drops for SRCNN at the ×4 upscaling setting,
with a PSNR drop of -0.4807 dB and an SSIM drop of -0.0086. Similarly, incorporating RL deconvolution as a learnable prior negatively impacted SRCNN performance at ×4, resulting in a decline of 0.4331 dB in PSNR and
0.0101 in SSIM.
These cases highlight that classical priors can be
particularly harmful when the prior assumptions mismatch the actual data distribution or conflict with the model's internal representation
capabilities. For instance, denoising may suppress informative high-frequency
details, whereas deconvolution may amplify noise or introduce
reconstruction artifacts. Such effects may become more pronounced
at higher upscaling factors, where recovering fine structural
information is particularly challenging.
Interestingly, BM3D preprocessing with EDSR at $\times4$
decreases PSNR by 0.1607 dB while increasing SSIM by 0.0116,
highlighting that the effects of classical priors may also
depend on the reconstruction quality metric.

\subsection{Architecture-Dependent Interactions with classical priors}\label{why-modern-dl-models-dont-benefit-1}

Modern DL-based SR architectures, such as SRCNN and EDSR,
possess the inherent capacity to implicitly learn optimal mappings from
degraded inputs to high-quality outputs. However, the effectiveness of incorporating additional restoration priors may vary according
to the network architecture and integration strategy.
The results in Table\ref{tab:baseline_scores} confirm the robustness of DL models like SRCNN and EDSR, even without preprocessing. For
instance, EDSR achieves \textbf{32.2636 dB (PSNR)} and \textbf{0.8847
(SSIM)} at ×2, indicating that its deep post-upsampling design
effectively captures enough context to reconstruct details from degraded
inputs. Also, learnable RL integration at $\times4$ reduces SRCNN performance by 0.4331 dB in PSNR and 0.0101 in SSIM, whereas the same
restoration approach improves EDSR performance by 0.2468 dB and 0.0228, respectively.

Such differences suggest that the interaction between
prior-based restoration and learned feature representations
may be architecture-dependent. DL models presumably learn internal analogs of deconvolution or denoising filters that are thoroughly optimized for specific task-related losses. Therefore, external priors might create a mismatch between pre-learned expectations and data-driven representations, which can be detrimental if these priors diverge from the noise or degradation patterns in the training data.

\subsection{The Risk of Over-Constraining Deep Models with Prior Knowledge}\label{when-domain-knowledge-misguides}

The findings provide in-depth insights into a hybrid learning framework.
While there is a strong incentive to utilize domain knowledge through
priors, the differing outcomes from various classical techniques and
model architectures (Tables II and III) suggest that merely including
classical priors is insufficient. The limitations seen with BM3D and RL
in Tables~\ref{tab:classical_preproc} and
\ref{tab:learnable_priors} highlight the fragility of fixed priors in
end-to-end learning systems. The moderate yet inconsistent gains
observed in the experiments suggest that there may be specific contexts
or conditions where classical priors yield minor advantages (like the
small enhancement in EDSR at ×4 with a learnable RL PSNR gain of 0.2468
dB and an SSIM gain of 0.0228). However, instead of hardcoding priors,
utilizing them through trainable mechanisms---or as regularization
constraints that evolve during training---may be more beneficial. In
summary, the experimental results and quantitative analysis collectively
challenge and strongly argue against incorporating classical priors into
contemporary DL SR frameworks. They recommend
well-designed, adaptive, and data-informed integrations of
domain-specific priors to effectively leverage their potential in
enhancing microscopy images.

The findings are restricted to the evaluated
restoration methods, SR architectures, and
SRCACO-2 dataset. Furthermore, the reported
performance differences characterize observed
reconstruction trends rather than statistically
established improvements across independent
training runs. Broader architectural,
cross-dataset, along with gradient-sensitive metrics such
as GMSD, and statistical validation
remains necessary to establish generalizability.

Overall, the results support a more selective and
adaptive integration of classical restoration priors,
rather than their indiscriminate incorporation into
deep microscopy SR pipelines.



\section{Conclusion}

This work presents a critical examination of hybrid SR pipelines that integrate classical image priors with DL models for enhancing microscopy images. The experiments on the fluorescence dataset reveal that while classical techniques can serve as informative preprocessing modules, their rigid application, particularly when not optimized correctly, will degrade performance and introduce biological aberrations. The findings suggest that the effectiveness of hybrid pipelines is highly contingent on the fidelity of the classical model, the alignment of degradation assumptions with actual imaging conditions, and the architectural capacity of the deep network.

Ultimately, this work argues for a more nuanced integration of domain knowledge in deep microscopy imaging. Rather than treating physics-based priors as drop-in modules, future research should explore differentiable approximations, co-training schemes, and biophysics-informed loss functions that allow classical insights to shape, rather than constrain, the learning process.

\begin{acks}
The authors would like to thank UGC for supporting the research via UGC-SRF.
\end{acks}

\bibliographystyle{ACM-Reference-Format}
\bibliography{ICVGIP-Latex-Template}

\section*{Supplementary Materials}
\subsection*{Training Setup and Configuration}
The following training configuration is applied to all models:

\begin{itemize}
\item
  Optimizer: Adam (\(\beta_1 = 0.9\), \(\beta_2 = 0.999\))
\item
  Learning Rate: \(1 \times 10^{-4}\) with cosine decay
\item
  Loss Function: \(L_1\) loss between predicted SR and ground truth HR
\item
  Batch Size: 8
\item
  Epochs: 100
\item
  Precision: Mixed precision training with AMP
\item
  Hardware: NVIDIA RTX 4070 GPU (8 GB)
\end{itemize}

Classical preprocessing blocks are applied only during the forward pass
(non-learnable) for one set of experiments, and as differentiable layers
(e.g., Richardson-Lucy loop unrolled) in the learnable variant.

\subsection*{Data and Code Availability}
The code and results can be found in the GitHub repository at: \textit{\url{https://github.com/hintonresearchlab/301_2_Microscopy}}



\end{document}